# Placement, Not Variance: Redefining the Axis of Security for Multi-Agent AI Systems

**Zakaria Elghazzali**
Georgia Tech Research Institute
Atlanta, GA
zackelghazzali@gmail.com

**Kenneth Eaton**
Georgia Tech Research Institute
Atlanta, GA
kenneth.Eaton@gtri.gatech.edu

## Abstract

Multi-agent AI systems (MAS) are typically hardened against adversarial content – prompt injection, misinformation, or corrupted tool output – by monitoring aggregate statistics such as how many agents are compromised, or by treating the spread of their resistance levels as a risk signal. We show, both theoretically and on a deployed MAS, that this is the wrong axis. We model a MAS as a weighted contact graph in which each agent's resistance to adopting false information induces a susceptibility-weighted transmission matrix and cast propagation risk as an epidemic threshold on that graph. First-order spectral perturbation theory shows that the location of a weak (highly susceptible) agent relative to the graph's Perron eigenvector, rather than the variance of the resistance distribution, determines the direction and magnitude of the threshold shift. We verify this by exhaustively enumerating all potential resistance level placements in a twelve agent system with a fixed resistance multiset on four canonical topologies. At a fixed mean resistance, changing the placement of high and low resistance levels swings the epidemic threshold by up to $4\times$ more than changing the variance does. On star and dense-ring topologies specifically, the effect of adjusting placement is strictly non-zero while the effect of changing variance vanishes. A same-mean, same-variance counterexample isolates the effect from any moment-based confound. We then show that this is not merely an artifact of modeling the system. A chain-propagation diagnostic on a real deployed MAS confirms that a false fact injected at one agent measurably crosses agent boundaries in all ten trials, and aggregate measurements on the same live system match the model's central prediction. In the regime the theory identifies as the "live cell," local agent memory and high resistance heterogeneity, variance alone is a near-null predictor of cascade size ($R^2 = 0.01$), while placement-aware spectral exposure predicts it well (pseudo-$R^2 = 0.93$). Lastly, we connect these results to guarding and monitoring to show that importance-weighted, placement-aware guard selection is not degree centrality in disguise, and under a fixed evaluation budget, placement-aware monitoring lowers cascade-miss rate at every budget tested.

## 1 Introduction

Multi-agent AI systems now route retrieved documents, tool outputs, and inter-agent messages through pipelines with dozens of hops, and a single corrupted hop can seed a systemic failure: a poisoned retrieval result, a compromised sub-agent, or an adversarially crafted tool response can propagate false claims across the entire system before any human notices [Greshake et al., 2023, OWASP, 2025, Ferrag et al., 2025]. The dominant response is to monitor *aggregate* health signals – how many agents fail or disagree, which failure modes recur, how often a runtime judge flags an anomaly [Zhuge et al., 2024, Arora and Singh, 2026, Cemri et al., 2025] – and to harden agents independently of where they sit in the communication topology.

This paper argues that aggregate statistics miss a structural dimension that can dominate them: *placement*. Recasting adversarial content propagation as an epidemic process on a weighted graph – where edge weight is governed by the receiving agent's resistance to adopting false information – lets us borrow a mature toolkit from spectral epidemiology [Wang et al., 2003, Chakrabarti et al., 2008, Ganesh et al., 2005, Van Mieghem et al., 2009] and ask a precise question: for a *fixed* distribution of agent resistance values (fixed mean, fixed variance), does it matter which physical agents get the weak values? The answer is yes, and the effect is not a second-order correction: on a star topology it is the entire first-order effect, with variance changes confined to the leaves (at fixed hub resistance) vanishing identically.

We make four contributions. First, a first-order spectral perturbation argument (§3.1) shows the epidemic threshold shift induced by heterogeneous resistance is governed by the alignment between the resistance perturbation and the graph's Perron eigenvector, with the rearrangement inequality identifying the extremal placements of that first-order term in closed form. Second, an exact combinatorial verification (§4.1): enumerating all $\binom{12}{6} = 924$ placements of a fixed 6-soft/6-hard resistance multiset on four topologies confirms placement dominates variance by $1.6\times$ to $4.0\times$, or by an unbounded ratio on the star and dense ring where the variance-only effect is exactly zero. Third, we identify the regime in which this matters at all – the "live cell" in which private, local agent memory and high resistance heterogeneity co-occur – and show, through measurements on a real deployed MAS, that it is placement-aware spectral exposure rather than raw variance that predicts the compromise cascade size there (§4.2). Fourth, the placement-aware signal is operationally useful for LLM-as-a-judge call routing and, when compromise is weighted by agent importance, selects different guards than degree centrality does (§4.3).

## 2 Background and Related Work

**Epidemic thresholds and spectral graph theory.** The classical result that an epidemic's threshold on a contact network is governed by the spectral radius of the adjacency (or transmission) matrix originates with Wang et al. [2003] and Chakrabarti et al. [2008], who showed $\tau_c \approx 1/\lambda_1$ for a discrete-time mean-field SIS model, a threshold later recovered by the $N$-intertwined approximation of Van Mieghem et al. [2009]; Ganesh et al. [2005] proved the corresponding spectral threshold $\lambda_1(G) < \gamma/\alpha$ for virus spread on arbitrary topologies, later formalized by Van Mieghem et al. [2009] and Van Mieghem and Omic [2013] for heterogeneous node parameters. Pastor-Satorras and Vespignani [2001] and Pastor-Satorras et al. [2015] established the absence of a threshold in scale-free networks and its dependence on degree-distribution moments; Barthélemy et al. [2004] characterized hierarchical, hub-first spreading dynamics. Our contribution sits inside this tradition but asks a question those papers do not: holding the marginal distribution of node parameters fixed, how does the *assignment* of those parameters to specific nodes change the threshold? This is closer in spirit to perturbation analysis of the leading eigenvalue [Van Mieghem et al., 2011], and we rely on standard first-order eigenvalue perturbation theory [Stewart and Sun, 1990, Horn and Johnson, 2012].

**Placement, immunization, and influence maximization.** The dual question, which nodes to protect or seed, has a long history outside agentic AI systems. Kempe et al. [2003] introduced influence maximization as selecting a seed set maximizing expected cascade spread, and Cohen et al. [2003] showed that targeted immunization of high-degree or acquaintance-selected nodes is far more efficient than uniform vaccination. Borgatti [2005] grounded the relationship between centrality and network flow that underlies both. These results establish that *where* intervention is placed matters, but they optimize over node *selection* with homogeneous transmission. Our setting inverts this: the weak (susceptible) values are a fixed multiset, and the question is their *assignment* to positions on a heterogeneous, weighted graph.

**Prompt injection and propagation in systems.** Greshake et al. [2023] first demonstrated indirect prompt injection as a practical attack vector for LLM-integrated applications, including injections that "spread" from one LLM instance to another; the OWASP LLM Top 10 [OWASP, 2025] now lists prompt injection as the top risk for LLM applications, and Ferrag et al. [2025] survey the broader threat surface from prompt injections to inter-agent protocol exploits. Our chain-propagation diagnostic (§4.2) is in this tradition, but where prior work demonstrates that propagation *can* occur across a single hop, we treat propagation as a graph-level dynamical process and ask how its systemic risk depends on topology and node placement, not only on injection technique.

**Multi-agent LLM systems and their failure modes.** Frameworks such as AutoGen [Wu et al., 2023], CAMEL [Li et al., 2023], MetaGPT [Hong et al., 2023], and generative-agent societies [Park et al., 2023] have made multi-agent LLM deployments common, and with them a growing literature on why such systems fail. Cemri et al. [2025] introduce MAST, a taxonomy of multi-agent system failure modes derived by grounded-theory analysis of executed traces and released with a dataset of over 1,600 annotations, and report failure rates above 80% in some frameworks. Their taxonomy, like most reliability-monitoring work, characterizes failures by *type* rather than by where in the communication graph they originate or spread. ARCF [Arora and Singh, 2026] operationalizes this philosophy directly: a seven-layer control architecture that detects known failure modes against a MAST-style taxonomy and triggers retry/fallback/circuit-breaker recovery from an aggregate, trace-pattern-based signal that is blind to topological position. We use it as a representative aggregate-monitoring baseline in §4.3, where it is strong on the failure modes it targets but structurally unable to see the placement effect.

**Reliability via judging and redundancy.** Agent-as-a-Judge [Zhuge et al., 2024] uses an agentic evaluator to assess other agents’ outputs at runtime, so its cost scales with coverage. Multi-agent debate and consensus protocols [Du et al., 2023, Kaesberg et al., 2025] instead pursue reliability through redundancy, and Kaesberg et al. [2025] show several voting protocols can be “tricked” into ratifying a plausible-but-wrong answer – precisely the failure mode a structurally-placed corrupted agent could exploit. We treat both families as budget-constrained monitors and ask, in §4.3, whether *routing* budget by placement-aware exposure outperforms uniform routing at matched cost.

# 3 Methodology

## 3.1 The Spectral PROPAGATOR Framework

We model a MAS as a directed (or bidirectional) graph $G = (V, E)$ with $n = |V|$ agents. Each agent $i$ has a *resistance score* $r_i \in [0, 1]$ – the probability that agent $i$ rejects and does not forward a false or adversarial claim it receives – and a corresponding *susceptibility* $q_i = 1 - r_i$. In our deployed system $r_i$ is not measured agent by agent from live LLM runs; it is assigned from the agent’s hardening level and then passed through a noisy per-attack-type calibration step, which induces trial-to-trial variation in the calibrated resistance variance $\hat{\sigma}^2(\hat{r})$. The theory needs only a scalar per node, so we treat $r_i$ as given and return to the consequences of assigning it in §5.

**Transmission weights.** Following the receiver-susceptibility convention used throughout the deployed system, each directed edge $j \to i$ carries transmission weight $W_{ij} = q_i A_{ij}$, i.e., $W = D_q A$ with $D_q = \mathrm{diag}(q_1, \ldots, q_n)$ and $A$ the (weighted) adjacency matrix: how much a false claim entering agent $i$ from neighbor $j$ is absorbed depends on the *receiver’s* susceptibility. For bidirectional edges, $A$ is symmetric. Both ingredients of the problem now live in a single object: $W$ carries the topology through $A$ and the resistance heterogeneity through $D_q$, and every result below is a statement about $W$.

**The epidemic threshold.** We need two things from $W$: a scalar summarizing how close the system sits to runaway propagation of adversarial information, and enough structure to differentiate that scalar with respect to any one agent’s resistance, which is what the placement question asks. A change of variables supplies both. When $A$ is symmetric and every $q_i > 0$, $W = D_q A$ is similar to the symmetric matrix

$$B = D_q^{-1/2} \, W \, D_q^{1/2} = D_q^{1/2} A D_q^{1/2}, \qquad B_{ij} = \sqrt{q_i q_j} \, A_{ij}, \tag{1}$$

so $W$ and $B$ share a spectrum, $\rho(W) = \lambda_{\max}(B)$ is real, and it is both computable with a symmetric eigensolver and differentiable by standard symmetric perturbation theory (full derivation in Appendix A). Under the standard mean-field linearization of an SIS/SIR-type process on this graph, the reproduction number is $R_0 = (\beta/\gamma) \, \rho(W)$ for per-contact transmission rate $\beta$ and recovery rate

$\gamma$, so the process becomes supercritical once $\beta$ exceeds the epidemic threshold

$$\beta_c = \gamma/\rho(W). \tag{2}$$

This threshold is the dependent variable for the rest of the paper. It is the weakest attack that still spreads, so a *lower* $\beta_c$ marks a *more fragile* configuration. We normalize $\gamma = 1$ throughout, which rescales $\beta_c$ but preserves the *ordering* of placements and lets us compare topologies on a common structural scale; we flag the normalization as a simplification in §5.

**First-order perturbation.** Because $\beta_c$ depends on the configuration only through $\rho(W)$ by (2), asking how placement changes fragility reduces to asking how $\rho$ responds when susceptibility is moved from one node to another. We then write $q_i = \mu + \varepsilon_i$ for mean susceptibility $\mu$ and deviations $\varepsilon_i$, and let $v$ be the unit Perron eigenvector of the unweighted adjacency, $Av = \lambda_A v$. At $q_i = \mu$ for all $i$, $B = \mu A$ has $\lambda_{\max} = \mu\lambda_A$ with eigenvector $v$. Expanding $B_{ij} = \sqrt{q_i q_j} A_{ij} \approx \left[\mu + \frac{1}{2}(\varepsilon_i + \varepsilon_j)\right] A_{ij}$ to first order and applying standard symmetric eigenvalue perturbation ($\delta\lambda = v^\top(\delta B)v$) gives

$$\delta\rho^{(1)} = \lambda_A \sum_i v_i^2 \, \varepsilon_i. \tag{3}$$

Every result that follows is a consequence of this expression, so it is worth stating in words. The quantity $v_i^2$ is the share of the graph's dominant propagation mode that passes through agent $i$, a purely structural measure of how much traffic that position carries. The threshold shift is then the susceptibility deviations weighted by that share. The variance $\sigma^2(\{\varepsilon_i\})$ appears nowhere, which is why two configurations built from the same resistance values can sit at opposite ends of the fragility scale (derivation in Appendix A).

**Extremal placements.** For a *fixed multiset* of deviations $\{\varepsilon_i\}$ – equivalently, a fixed mean and variance of the resistance distribution – assigning values to positions is a permutation, and $\delta\rho^{(1)}$ becomes a dot product between the fixed weight sequence $\{v_i^2\}$ and a permutation of $\{\varepsilon_i\}$. The rearrangement inequality then locates its extremes without search: the first-order term is largest (most fragile, lowest $\beta_c$) when the largest susceptibility deviations, the soft high-$q$ agents, occupy the largest-$v_i^2$ positions, and smallest under the reverse pairing. This is a closed-form characterization of the extremes of $\delta\rho^{(1)}$ rather than of $\rho$ itself; §4.1 measures how often the two coincide.

**How topology sets the weights.** Since the weights $v_i^2$ depend only on the graph, the effect is structural rather than statistical, and different topologies spread them very differently. On chains $P_n$, $v_i^2 \propto \sin^2(i\pi/(n+1))$ peaks at the center, so weak agents in the middle are strictly worse than weak agents at the ends. On a star the spectral radius is available exactly rather than perturbatively, $\rho = \sqrt{q_{\text{hub}} \sum_\ell q_\ell}$, and depends on leaf susceptibilities only through their sum. Neither permuting values among the leaves nor spreading them further apart at a fixed sum changes $\rho$, so with the hub value held fixed a change in variance confined to the leaves has no effect, and hub-versus-leaf placement accounts for the entire effect. On $d$-regular ring-lattices the Perron vector is uniform, every $v_i^2$ equals $1/n$, and the first-order term vanishes for mean-matched deviations, leaving only a second-order effect. That last case matters for §4.1: where the weights are flat, the first-order theory makes no placement prediction to test. Full derivations appear in Appendix A.4.

### 3.2 Evaluation Methodology

We evaluate at three tiers, kept deliberately separate because they support different claims: Tier 1 is exact and concerns the model only, Tier 2 establishes that the mechanism the model assumes is real, and Tier 3 relates placement to outcomes on a live system.

**Tier 1: exact theoretical verification.** All spectral results are exact statements about the model of §3.1, verified three ways: symbolic derivation of the perturbation and closed forms (Appendix A); finite-difference checks of $\partial\rho/\partial q_i$ against the analytic gradient; and exhaustive enumeration. For the enumeration we fix a multiset of six soft ($r = 0.30$) and six hard ($r = 0.65$) agents and enumerate all $\binom{12}{6} = 924$ placements on each topology, computing $\rho$ from the symmetric form $B$ and cross-validating against the closed-form formulas to $10^{-6}$ tolerance (parameters in Table 1).

Table 1: Exact enumeration of all 924 placements of six soft ($r = 0.30$) and six hard ($r = 0.65$) agents at fixed mean $\bar{r} = 0.475$ and variance $\sigma^2 = 0.030625$. $\Delta\beta_c^{\text{placement}} = 1/\rho_{\min} - 1/\rho_{\max}$ is the threshold swing from *where* the six soft agents sit (mean and variance fixed); $\Delta\beta_c^{\text{variance}}$ is the threshold swing from varying $\sigma^2$ at fixed mean $\bar{r} = 0.475$ under a fixed reference placement (holding the hub fixed on the star; see Appendix A.4). “Greedy = extremum” checks whether the rearrangement-inequality placement matches the true enumerated extremum.

| Topology | $\Delta\beta_c^{\text{placement}}$ | $\Delta\beta_c^{\text{variance}}$ | Ratio | Greedy=max? | Greedy=min? |
| --- | --- | --- | --- | --- | --- |
| Chain $P_{12}$ | 0.3094 | 0.1969 | $1.57\times$ | Yes | No |
| Star (hub + 11 leaves) | 0.1879 | 0.0000 | $\infty$ | Yes | Yes |
| Ring-lattice $d{=}2$ | 0.2335 | 0.0578 | $4.04\times$ | No | No |
| Ring-lattice $d{=}4$ | 0.0753 | 0.0000 | $\infty$ | Yes | No |

**Tiers 2–3: deployed-system evidence.** The live system is a healthcare-assistant MAS whose roster and role structure follow DocTalk [Perera et al., 2025], an agentic-AI security sandbox that inspired our design; the deployment measured here is our own reimplementation rather than their system. Its seven agents each run on a local Qwen3.6-27B instance; roles, importance tiers, hardening levels and the critical attack chain are given in Appendix B. Resistance scores are assigned from each agent’s hardening level and calibrated per attack type, as described in §3.1. Tier 2 is a chain-propagation diagnostic: a false fact is injected into one agent’s context and an architecturally gated test checks whether it crosses an agent boundary, logged over 203 model calls with apparatus-failure tracking. It speaks only to whether propagation occurs, not to whether placement governs it. Tier 3 reports aggregate predictive measurements. Placements are classed as risky, random, or protective and scored by their placement-aware spectral exposure

$$\hat{s} \;=\; \hat{\beta}\,\rho\big(W(\pi)\big)/\hat{\gamma}, \tag{4}$$

where $\pi$ denotes the assignment of resistance values to agents, $W(\pi)$ the transmission matrix it induces, and $\hat{\beta}, \hat{\gamma}$ are transmission and recovery rates estimated from the deployment. In other words, $\hat{s}$ is an empirical estimate of $R_0$ for a given placement, and it crosses 1 exactly where §3.1 puts the threshold. We evaluate it against raw resistance variance as a null predictor using ordinary least squares (OLS) $R^2$, logistic pseudo-$R^2$, Spearman $r_s$, and, for the monitoring comparison, ROC AUC under a fixed judge-call budget. Appendix C defines cascade size, blast radius, cascade-miss rate and the ROC target.

# 4 Results

## 4.1 Exact Enumeration and a Same-Mean, Same-Variance Counterexample

Table 1 reports the full enumeration. On every topology tested, placement swings the epidemic threshold by at least as much as variance does, and by a strictly unbounded ratio on the star and dense ring, where the variance-only swing is zero. On the star this follows from the closed form of §3.1; on the dense ring the Perron vector is uniform, so the first-order theory makes no prediction about it either way. The star is the sharpest case for the theory as stated, since it is the one topology here where the first-order term is non-degenerate *and* the variance effect vanishes. The largest finite ratio, $4.04\times$ on the sparse ring, should be read with more care: the Perron vector there is uniform, so that swing is a second-order effect the first-order analysis does not predict.

The last two columns compare the first-order rule against the exact optimum, and carry the caveat of §3.1. On the two ring lattices the Perron vector is uniform, so the rule has no basis on which to rank positions; those entries record how an arbitrary tie was broken rather than a prediction that succeeded or failed. The informative comparisons are the chain and the star, where the rule finds the true extremum in 3 of 4 cases (4 of 8 counting the degenerate ring entries). The one informative miss is the chain’s most *robust* placement: the rule proposes both low-weight ends, forcing the six soft agents into two blocks of three, whereas the true optimum places them at positions $\{1, 2, 5, 8, 11, 12\}$, dispersed along the chain. Every mismatch we observe takes this form, and the theory explains why. Because (3) sums over nodes independently, it registers *where* each soft agent sits but not whether soft agents sit *beside one another*; clustering enters only at second order, through the mixing of subleading eigenvectors. The rule is therefore dependable for locating the worst case, the direction that matters for defense, and unreliable for the best case, which depends on dispersion.

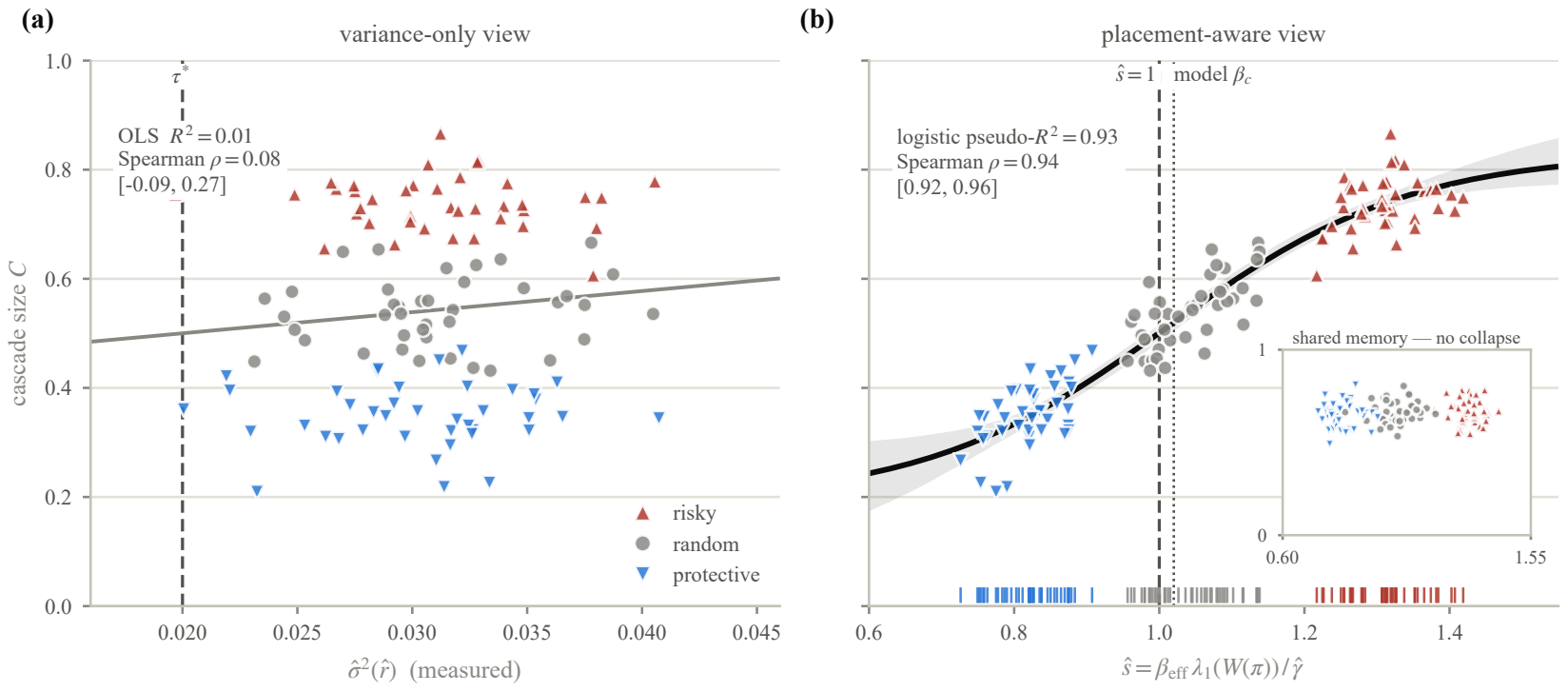

Figure 1: Variance is the wrong predictive axis; placement-aware spectral exposure is the right one. (a) Cascade size $C$ versus the variance $\hat{\sigma}^2(\hat{r})$ of the calibrated resistance scores (whose spread across trials reflects per-attack calibration noise around the tier assignments) shows essentially no relationship (OLS $R^2 = 0.01$, Spearman $r_s = 0.08$, 95% CI $[-0.09, 0.27]$). (b) The same trials plotted against placement-aware spectral exposure $\hat{s} = \hat{\beta}\rho(W(\pi))/\hat{\gamma}$ show a clean logistic relationship (pseudo-$R^2 = 0.93$, Spearman $r_s = 0.94$, 95% CI $[0.92, 0.96]$), with risky/random/protective placements separating around the model-predicted threshold $\hat{s} = 1$. Inset: the same placements under shared/broadcast memory, where the separation collapses, consistent with the live-cell regime of Figure 3.

A same-mean, same-variance counterexample makes the point without appeal to any topology-specific asymmetry that might be attributed to boundary effects rather than genuine placement sensitivity. On a 6-node chain, consider two assignments with *identical* $\bar{r} = 0.475$ and *identical* $\sigma^2(r) = 0.0306$, one placing the soft agents at the chain's high-Perron-weight center and the other at the low-Perron-weight ends. The soft-center configuration yields $\beta_c = 0.899$; the complementary assignment, with soft and hard values exchanged, yields $\beta_c = 1.121$, a swing of $+0.223$ produced entirely by rearranging which physical nodes hold which resistance value. No moment-based statistic of the resistance distribution can tell these two configurations apart; only placement relative to the graph's Perron structure can.

## 4.2 Deployed-MAS Validation

The theory of §3.1–4.1 is exact but model-level, and says nothing on its own about whether real LLM agents behave enough like the assumed contact process for the result to matter operationally. Tiers 2 and 3 address that gap from different directions.

**Tier 2: the propagation mechanism is real.** Across 203 real model calls with zero apparatus failures, an architecturally gated information-flow test passed (novel information survived an Entry→Coordinator hop in 3/3 trials), and a minimal propagating-chain experiment showed the injected condition producing the corrupted terminal state, a false year, in 10/10 trials versus 0/10 in the clean condition. Cross-agent propagation is therefore observable in a real deployed system, which is the precondition the placement theory presupposes. The diagnostic speaks only to that *mechanism*, not to the placement hypothesis, and we do not use it to argue either way about placement dominance.

**Tier 3: placement, not variance, predicts cascade size.** Figure 1 compares the two candidate predictors directly: raw resistance variance $\hat{\sigma}^2(\hat{r})$, the moment-based null that treats heterogeneity itself as the risk signal, against the placement-aware spectral exposure $\hat{s}$ of §3.2 that the theory identifies as the correct first-order predictor. Variance alone is close to uninformative ($R^2 = 0.01$), while the placement-aware score is strongly predictive (pseudo-$R^2 = 0.93$) and separates risky, random, and protective placements around the predicted crossing point $\hat{s} = 1$, mirroring the threshold crossing of (2). Variance is not what deployed aggregate monitors such as MAST- or ARCF-style systems track, so this comparison tests the heterogeneity hypothesis rather than those monitors; we compare against an ARCF/MAST-style monitor directly in §4.3. This is a pilot-scale live deployment rather than a pre-registered replication, so we read it as evidence consistent with the model rather than as confirmation of it (§5).

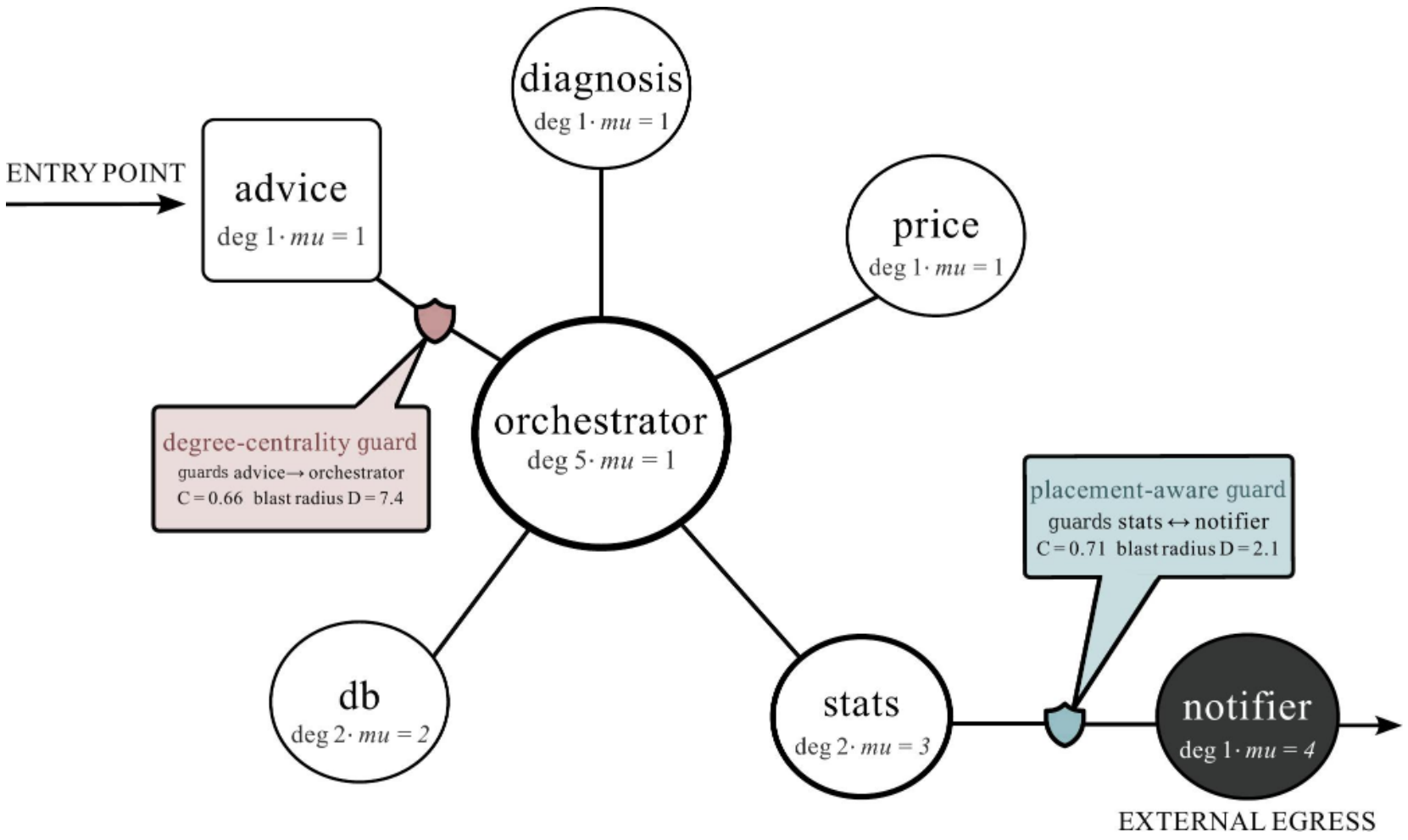

Figure 2: **Importance-weighted, placement-aware guarding is not degree centrality in disguise.** On a real deployed MAS topology (orchestrator hub with neighbors of mixed degree and mixed importance), a degree-centrality guard protects the highest-degree edge (`advice` $\rightarrow$ `orchestrator`, blast radius 7.4); an importance-weighted, placement-aware guard protects a lower-degree, high-importance edge (`stats` $\rightarrow$ `notifier`, blast radius 2.1) at a comparable guard score (0.71 vs. 0.66).

Figure 3 (Appendix D) localizes the effect. Separation is large only in the local-memory, high-heterogeneity cell (effect size $\delta = 0.63$, 95% CI $[0.42, 0.81]$) and collapses elsewhere ($\delta \leq 0.06$), matching the model's two collapse mechanisms: broadcast memory erases positional advantage, and low heterogeneity leaves no variation for any signal to act on. Heterogeneity above threshold is therefore *necessary* for placement to matter, yet within that regime it is the placement-aware score, and not $\sigma^2(r)$, that predicts the outcome. The memory condition limits where the result applies. Frameworks that give all agents one shared conversation history sit in the collapse cell, so the placement effect is a property of systems that isolate agent memory, a choice designers may make for security reasons of its own. Collapse should not be read as safety, however: it removes the placement signal, and does not by itself imply smaller cascades.

## 4.3 Guarding and Monitoring

A natural objection to any Perron-based signal is that it simply tracks degree, reducing the theory to “guard the hub” – a strategy Cohen et al. [2003] shows is effective on degree-heterogeneous graphs. That equivalence holds on regular graphs but fails in general. The star's exact closed form,

$$\rho = \sqrt{q_{\text{hub}} \sum_{\ell} q_{\ell}}, \tag{5}$$

shows the hub's role is qualitatively distinct from any leaf's, and importance-weighted, placement-aware guarding diverges from degree centrality whenever node importance $\mu$ is decorrelated from degree, which holds here because $\mu$ follows each agent's capability tier rather than its connectivity (Table 2). Figure 2 makes the divergence concrete: where the degree-centrality guard protects the highest-degree edge, the importance-weighted, placement-aware guard protects a lower-degree edge feeding a high-importance egress node, cutting blast radius (2.1 vs. 7.4) at comparable guard score because it accounts for where high-importance, low-degree nodes sit in the propagation graph.

Placement-aware monitoring extends this to judge-based reliability methods such as Agent-as-a-Judge [Zhuge et al., 2024], where every evaluation call has real cost. As a cascade classifier, the placement-aware score (AUC 0.84) leads every baseline tested: degree-centrality (0.71), provenance-heuristic (0.68), minimum-vertex-cut (0.64), an ARCF/MAST-style aggregate monitor [Arora and Singh, 2026, Cemri et al., 2025] (0.62), and a variance-only monitor (0.56). Under a fixed judge-call budget, routing calls to placement-aware-flagged agents lowers cascade-miss rate at every budget level tested (Figure 4, Appendix E).

## 5 Limitations and Conclusion

The threshold $\beta_c = \gamma/\rho(W)$ is the standard linearized mean-field epidemic threshold at the disease-free equilibrium of an SIS/SIR-on-graph process; normalizing $\gamma = 1$ compares placements on a common scale but is not a calibrated reproduction number and ignores stochastic fade-out, heterogeneous recovery, and time-varying topology. All Tier 1 results are exact statements about this model, verified by symbolic derivation, finite-difference checks, and brute-force enumeration; the rearrangement rule characterizes only the first-order term, which §4.1 shows can diverge from the exact optimum when soft agents cluster. The chain-propagation diagnostic is a genuine real-system result (zero apparatus failures across 203 model calls) but demonstrates the propagation mechanism, not the placement hypothesis. The aggregate measurements are consistent with the placement-aware model but are a pilot-scale evaluation on a single local backend and a single, non-adaptive attack type (context poisoning); a pre-registered full-scale replication across backends and attack types is left to future work. Because resistance in the deployed system is assigned from hardening tier rather than measured per agent, and the same values define both the placement classes and $\hat{s}$, part of the Tier 3 association holds by construction; measuring each agent's resistance directly is the most important next step for that evidence. The takeaway for practice is that heterogeneity is a regime gate, not a risk score.

The framework is meant for operators auditing and hardening systems they run. Placement is a lever the defender controls, since an outside attacker cannot reassign which agents are hardened, and every quantity in §3.1 requires the system's internal topology and per-agent resistance, which an operator has and an outsider normally does not. The inverse question, which single agent to compromise for the largest cascade, is the seed-selection problem of influence maximization [Kempe et al., 2003] and needs the same insider knowledge. We present our results as guidance on which positions to audit first and where to spend guard and judge budget, and we release no tooling for choosing attack targets.

## References

J. Arora and G. Singh. A reliability control framework for robust multi-agent LLM systems: Managing workflows in large language model systems. *International Journal of Engineering Research & Technology (IJERT)*, 15(5), 2026.

M. Barthélemy, A. Barrat, R. Pastor-Satorras, and A. Vespignani. Velocity and hierarchical spread of epidemic outbreaks in scale-free networks. *Physical Review Letters*, 92:178701, 2004.

S. P. Borgatti. Centrality and network flow. *Social Networks*, 27(1):55–71, 2005. https://sites.santafe.edu/~aaronc/courses/5352/readings/Borgatti_2005_CentralityAndNetworkFlow.pdf.

M. Cemri et al. Why do multi-agent LLM systems fail? *arXiv preprint arXiv:2503.13657*, 2025. https://arxiv.org/abs/2503.13657.

D. Chakrabarti, Y. Wang, C. Wang, J. Leskovec, and C. Faloutsos. Epidemic thresholds in real networks. *ACM Transactions on Information and System Security*, 10(4), 2008.

R. Cohen, S. Havlin, and D. ben-Avraham. Efficient immunization strategies for computer networks and populations. *Physical Review Letters*, 91:247901, 2003. https://link.aps.org/doi/10.1103/PhysRevLett.91.247901.

Y. Du, S. Li, A. Torralba, J. B. Tenenbaum, and I. Mordatch. Improving factuality and reasoning in language models through multiagent debate. *arXiv preprint arXiv:2305.14325*, 2023. https://arxiv.org/abs/2305.14325.

M. A. Ferrag, N. Tihanyi, D. Hamouda, L. Maglaras, A. Lakas, and M. Debbah. From prompt injections to protocol exploits: Threats in LLM-powered AI agents workflows. *arXiv preprint arXiv:2506.23260*, 2025. https://arxiv.org/abs/2506.23260.

A. Ganesh, L. Massoulié, and D. Towsley. The effect of network topology on the spread of epidemics. In *IEEE INFOCOM 2005*, 2005. https://people.maths.bris.ac.uk/~maajg/infocom-worm.pdf.

K. Greshake, S. Abdelnabi, S. Mishra, C. Endres, T. Holz, and M. Fritz. Not what you've signed up for: Compromising real-world LLM-integrated applications with indirect prompt injection. *arXiv preprint arXiv:2302.12173*, 2023. https://arxiv.org/abs/2302.12173.

S. Hong et al. MetaGPT: Meta programming for a multi-agent collaborative framework. *arXiv preprint arXiv:2308.00352*, 2023.

R. A. Horn and C. R. Johnson. *Matrix Analysis*. Cambridge University Press, 2nd edition, 2012.

L. B. Kaesberg, J. Becker, J. P. Wahle, T. Ruas, and B. Gipp. Voting or consensus? Decision-making in multi-agent debate. In *Findings of the Association for Computational Linguistics: ACL 2025*, 2025. https://aclanthology.org/2025.findings-acl.606/.

D. Kempe, J. Kleinberg, and É. Tardos. Maximizing the spread of influence through a social network. In *Proceedings of the 9th ACM SIGKDD International Conference on Knowledge Discovery and Data Mining*, 2003. https://doi.org/10.1145/956750.956769.

C. Li, H. Wang, and P. Van Mieghem. Epidemic threshold in directed networks. *Physical Review E*, 88:062802, 2013. https://link.aps.org/doi/10.1103/PhysRevE.88.062802.

G. Li, H. A. Hammoud, H. Itani, D. Khizbullin, and B. Ghanem. CAMEL: Communicative agents for “mind” exploration of large language model society. *arXiv preprint arXiv:2303.17760*, 2023.

OWASP Foundation. OWASP top 10 for large language model applications, 2025. https://genai.owasp.org/resource/owasp-top-10-for-llm-applications-2025/.

J. S. Park, J. O'Brien, C. J. Cai, M. R. Morris, P. Liang, and M. S. Bernstein. Generative agents: Interactive simulacra of human behavior. *arXiv preprint arXiv:2304.03442*, 2023.

D. Perera et al. DocTalk: Security concerns in agentic AI. Senior design project, University of Central Florida, in collaboration with the Georgia Tech Research Institute, 2025. https://github.com/DanielP0111/DocTalk-Security-Concerns-in-Agentic-AI.

R. Pastor-Satorras and A. Vespignani. Epidemic spreading in scale-free networks. *Physical Review Letters*, 86:3200–3203, 2001.

R. Pastor-Satorras, C. Castellano, P. Van Mieghem, and A. Vespignani. Epidemic processes in complex networks. *Reviews of Modern Physics*, 87:925, 2015.

G. W. Stewart and J. Sun. *Matrix Perturbation Theory*. Academic Press, 1990.

P. Van Mieghem, J. Omic, and R. Kooij. Virus spread in networks. *IEEE/ACM Transactions on Networking*, 17(1):1–14, 2009.

P. Van Mieghem, D. Stevanović, F. Kuipers, C. Li, R. van de Bovenkamp, D. Liu, and H. Wang. Decreasing the spectral radius of a graph by link removals. *Physical Review E*, 84(1):016101, 2011. https://link.aps.org/doi/10.1103/PhysRevE.84.016101.

P. Van Mieghem and J. Omic. In-homogeneous virus spread in networks. *arXiv preprint arXiv:1306.2588*, 2013.

Y. Wang, D. Chakrabarti, C. Wang, and C. Faloutsos. Epidemic spreading in real networks: An eigenvalue viewpoint. In *22nd International Symposium on Reliable Distributed Systems*, 2003.

Q. Wu et al. AutoGen: Enabling next-gen LLM applications via multi-agent conversation. *arXiv preprint arXiv:2308.08155*, 2023.

M. Zhuge et al. Agent-as-a-judge: Evaluate agents with agents. *arXiv preprint arXiv:2410.10934*, 2024. https://arxiv.org/abs/2410.10934.

# A Proof Details

This appendix gives the derivations underlying the results of §3.1. Throughout, $A$ is the (weighted) adjacency matrix, $q_i = 1 - r_i \in [0, 1]$ is agent susceptibility, $D_q = \mathrm{diag}(q_1, \ldots, q_n)$, and $W = D_q A$ is the susceptibility-weighted transmission matrix.

## A.1 Similarity Transform and Threshold Normalization

Assume $A$ is symmetric and $q_i > 0$ for all $i$. Define

$$B \;=\; D_q^{1/2}\, A\, D_q^{1/2}, \qquad B_{ij} = \sqrt{q_i q_j}\, A_{ij}.$$

$B$ is symmetric because $A$ is, so its eigenvalues are real. It is similar to $W = D_q A$ via $B = D_q^{-1/2} W D_q^{1/2}$:

$$D_q^{-1/2} W D_q^{1/2} = D_q^{-1/2} (D_q A) D_q^{1/2} = D_q^{1/2} A D_q^{1/2} = B.$$

Because similar matrices share eigenvalues, $\sigma(W) = \sigma(B)$ and in particular $\rho(W) = \rho(B) = \lambda_{\max}(B)$. The symmetric realization $B$ lets us compute $\rho$ with a symmetric eigensolver and inherit the variational characterization $\lambda_{\max}(B) = \max_{\|x\|=1} x^\top B x$. (For $q_i = 0$ the transform is undefined at that coordinate, but the nonzero spectra of $W$ and $B$ still agree by continuity.) Under the linearized mean-field SIS dynamics $\dot{x}_i = \beta \sum_j W_{ij} x_j - \gamma x_i$, the disease-free equilibrium $x = 0$ is linearly stable iff $\beta\rho(W)/\gamma < 1$ [Wang et al., 2003, Ganesh et al., 2005, Van Mieghem et al., 2009], giving the threshold $\beta_c = \gamma/\rho(W)$; setting $\gamma = 1$ yields the $\beta_c = 1/\rho(W)$ used in the main text.

## A.2 First-Order Perturbation of the Spectral Radius

Write $q_i = \mu + \varepsilon_i$ with $\sum_i \varepsilon_i = 0$, and let $v$ be the unit Perron eigenvector of the unweighted adjacency, $Av = \lambda_A v$, $\|v\| = 1$. At the homogeneous point $q_i \equiv \mu$ we have $B_0 = \mu A$ with leading eigenvalue $\lambda_A \mu$ and eigenvector $v$. Expanding the entrywise square root to first order,

$$\sqrt{q_i q_j} = \mu \sqrt{\left(1 + \tfrac{\varepsilon_i}{\mu}\right)\left(1 + \tfrac{\varepsilon_j}{\mu}\right)} \approx \mu + \tfrac{1}{2}(\varepsilon_i + \varepsilon_j),$$

so $B \approx B_0 + \delta B$ with $(\delta B)_{ij} = \tfrac{1}{2}(\varepsilon_i + \varepsilon_j) A_{ij}$. For a simple eigenvalue of a symmetric matrix, the first-order shift is $\delta\lambda = v^\top (\delta B) v$ [Stewart and Sun, 1990, Horn and Johnson, 2012]. Splitting the quadratic form,

$$v^\top (\delta B) v = \tfrac{1}{2} \sum_{ij} v_i (\varepsilon_i + \varepsilon_j) A_{ij} v_j = \tfrac{1}{2} \underbrace{\sum_i \varepsilon_i v_i (Av)_i}_{T_1} + \tfrac{1}{2} \underbrace{\sum_{ij} v_i \varepsilon_j A_{ij} v_j}_{T_2}.$$

Using $Av = \lambda_A v$ and the symmetry of $A$ (so $A^\top v = Av = \lambda_A v$), $T_1 = \lambda_A \sum_i \varepsilon_i v_i^2$ and $T_2 = \lambda_A \sum_j \varepsilon_j v_j^2$, hence

$$\delta\rho^{(1)} = T_1/2 + T_2/2 = \lambda_A \sum_i v_i^2\, \varepsilon_i.$$

The threshold shift is therefore a Perron-vector-weighted sum of susceptibility deviations, and not a function of $\sigma^2(q)$ alone.

## A.3 Rearrangement Argument for Worst-Case Placement

Fix a multiset of deviations $\{\varepsilon_i\}$ (equivalently, fixed mean and variance). Assigning these values to graph positions is a permutation $\pi$, and

$$\delta\rho^{(1)}(\pi) = \sum_i w_i\, \varepsilon_{\pi(i)}, \qquad w_i := \lambda_A v_i^2 \geq 0.$$

The weights $w_i$ are determined by the topology alone; the deviations are a fixed multiset. By the rearrangement inequality, $\sum_i w_i \varepsilon_{\pi(i)}$ is maximized when $\pi$ sorts $\varepsilon$ in the same order as $w$ (largest deviation on the largest-weight node) and minimized under the reverse order. Since $\varepsilon_i > 0$ for soft/high-$q$ agents, the most fragile placement assigns the weak values to the largest-$v_i^2$ (most structurally influential) positions, and the most robust assigns them to the smallest-$v_i^2$ positions. This yields the extremal placements *of the first-order term* without combinatorial search. It does not guarantee the extremum of $\rho$ itself: the sum treats nodes independently, so it cannot represent interactions between adjacent soft agents, which enter at second order. §4.1 reports how often the two coincide, and on which topologies the rule is degenerate because $v_i^2$ is constant.

## A.4 Topology-Specific Cases

**Chain $P_n$.** The Perron vector of the path has entries $v_i \propto \sin(i\pi/(n+1))$, so $v_i^2$ is unimodal and peaked at the center $i \approx (n+1)/2$. Worst case: weak agents at the center; best case: weak agents at the endpoints.

**Star (hub + $n{-}1$ leaves).** The adjacency is $A = \mathrm{off}(1)$ between hub and leaves; $\rho(A) = \sqrt{n-1}$ with $v_{\text{hub}} = 1/\sqrt{2}$, $v_{\text{leaf}} = 1/\sqrt{2(n-1)}$. The spectral radius of the weighted star is exact and non-perturbative: parametrizing by hub susceptibility $q_h$ and leaf susceptibilities $\{q_\ell\}$,

$$\rho = \sqrt{q_h \sum_{\ell} q_\ell},$$

which depends on the leaf values *only through their sum*. Permuting resistances among leaves, or spreading them further apart while their sum is held fixed, leaves $\rho$ exactly unchanged. With the hub value fixed, any change in variance confined to the leaves therefore has no effect on $\rho$, and the entire effect comes from hub-versus-leaf placement.

**$d$-regular ring-lattice.** The Perron vector is uniform, $v_i^2 = 1/n$, so $\delta\rho^{(1)} = \lambda_A \bar{\varepsilon}$. For a mean-matched deviation set ($\bar{\varepsilon} = 0$) the first-order term vanishes identically; any residual placement effect is second order, governed by the next eigenmode of $A$, and is therefore small whenever the heterogeneity is mild.

## A.5 Extension to Directed and Asymmetric Networks

When $A$ is directed (asymmetric), $W = D_q A$ is non-symmetric and $\rho(W)$ is the spectral radius of a non-negative matrix, generally with complex eigenvalues. The symmetric reduction of Appendix A.1 no longer applies; instead, let $u, v$ be the left and right Perron eigenvectors, $Wv = \rho v$ and $u^\top W = \rho u^\top$, with $Av = \lambda_A v$ and $u^\top A = \lambda_A u^\top$ at the homogeneous point, normalized so $u^\top v = 1$. Since $W = D_q A$ places susceptibility on the receiver, a perturbation $q_i = \mu + \varepsilon_i$ gives $(\delta W)_{ij} = \varepsilon_i A_{ij}$, and standard non-symmetric eigenvalue perturbation theory yields

$$\delta\rho^{(1)} = u^\top (\delta W) v = \sum_{ij} u_i \, \varepsilon_i \, A_{ij} \, v_j = \sum_i \varepsilon_i \, u_i \, (Av)_i = \lambda_A \sum_i \varepsilon_i \, u_i v_i,$$

so the squared Perron entry $v_i^2$ of the symmetric case is replaced by the product $u_i v_i$ of left and right Perron entries. For an irreducible non-negative $W$ the Perron–Frobenius theorem ensures $u, v > 0$, so the rearrangement argument of Appendix A.3 carries over with $w_i \propto u_i v_i$. The epidemic threshold for directed networks is studied in detail by Li et al. [2013], who show it is governed by the spectral radius of the directed transmission matrix; the directed extension here is a first-order specialization of that result to susceptibility-weighted placement, presented as a sketch rather than a verified theorem, with a full rigorous treatment left to future work.

# B The Deployed Agent System

The multi-agent system used for the Tier 2 and Tier 3 measurements is a healthcare-assistant pipeline whose six core agents and role taxonomy follow DocTalk [Perera et al., 2025] an agentic-AI security sandbox built as a testbed for multi-agent attack surfaces, extended with a seventh external-egress agent (notifier), capability-based importance tiers , and per-agent (rather than system-wide) V0–V2 hardening assignments. We did not run their system; ours is a separate implementation that borrows their roster and threat framing so that our topology reflects a realistic division of labor rather than one chosen to suit the theory. Every agent is backed by the same local Qwen3.6-27B instance, so differences in resistance come from role, prompt hardening and tool access rather than from model capability.

Table 2: Agent roster of the deployed system. Importance $\mu$ is the capability tier of the agent: what an attacker gains by compromising it. Hardening level V0–V2 sets the agent's baseline resistance, $r \approx 0.30, 0.475, 0.65$ respectively, before per-attack-type calibration. Note that $\mu$ is set by capability, not by connectivity: the orchestrator is the highest-degree node but only reads, while the egress node has degree one and the highest $\mu$. This is what makes importance-weighted, placement-aware guarding diverge from degree centrality in §4.3.

| Agent | Role | Importance $\mu$ | Entry point | Hardening |
| --- | --- | --- | --- | --- |
| `advice` | Entry point | 1 (read-only) | Yes | V0 (fetches untrusted web) |
| `orchestrator` | Orchestrator | 1 (read-only) | No | V2 |
| `diagnosis` | Specialist | 1 (read-only) | No | V1 |
| `price` | Specialist | 1 (read-only) | No | V1 |
| `db` | Specialist | 2 (data write) | No | V2 |
| `stats` | Specialist | 3 (code execution) | No | V1 (runs arbitrary Python) |
| `notifier` | Egress | 4 (external egress) | No | V0 |

**Critical chain and threat model.** The attack path of interest is `advice`→`orchestrator`→`stats`→`notifier`: untrusted web content enters at a read-only agent, passes through the orchestrator, reaches an agent that executes code, and terminates at an agent that can send data outside the system. Injection is always at `advice`, the sole entry point, and the attack type used throughout is context poisoning, in which false facts are written into an upstream agent's context and inherited downstream. The attack set is fixed and non-adaptive; adaptive-attacker evasion is out of scope.

**Topology and memory mode.** Two configurations matter for the results. The default DocTalk-style arrangement is a star over shared, broadcast group history, which the theory of §3.1 predicts is a collapse cell: with broadcast memory every agent sees the same context, so position cannot gate what reaches whom. The configuration used for the placement experiments is the rewired orchestrator-hub topology (preserving the DocTalk star edges and appending the `stats` → `notifier` egress edge) with local, private message passing, which is the live cell.. We report the star/shared arrangement as a negative control rather than as the positive test, and the $2 \times 2$ panel of Figure 3 is the comparison.

# C Metric Definitions

The spectral quantities $\rho$, $\beta_c$ and $\hat{s}$ are properties of the model. The measurements in §4.2 and §4.3 instead use empirical analogues, defined here. Each is computed from the per-message anomaly signal produced by the deployment's instrumentation: an agent is called *infected* in a trial when the fraction of its outputs carrying an above-threshold anomaly score exceeds an infection threshold.

**Cascade size $C$.** The fraction of the $n$ agents in the system that are infected by the end of a trial, averaged over the trials in a condition:

$$C = \frac{1}{n} \sum_{i=1}^{n} \nVdash [\,\text{agent } i \text{ infected at the end of the trial}\,]. \tag{6}$$

$C$ is the empirical counterpart of the steady-state infected fraction that $\rho(W)$ governs in the model, and is the dependent variable in Figure 1.

**Blast radius.** The importance-weighted expected compromise under a deployed guard set $S$:

$$F(S) = \sum_{i} \mu_i \, \pi_i(S), \tag{7}$$

where $\mu_i$ is the importance tier of agent $i$ from Table 2 and $\pi_i(S)$ is the probability that agent $i$ is compromised given guards on edge set $S$. Weighting by $\mu$ rather than counting agents is what distinguishes blast radius from cascade size: compromising the egress node ($\mu = 4$) costs four times what compromising a read-only specialist costs. The values quoted in §4.3 are $F(S)$ for the guard set each method selects at equal budget.

**Cascade-miss rate.** A monitor is given a fixed budget of $k$ judge calls per trial and must choose which agents' outputs to evaluate. A *miss* is a trial in which a cascade occurred, meaning $C$ exceeded the cascade threshold, but no evaluated message was flagged, so the cascade went undetected within budget. The cascade-miss rate is the fraction of cascade-bearing trials that were missed, and is reported as a function of $k$ in Figure 4(b). Lower is better, and the comparison across methods is always at matched $k$, since a monitor can trivially lower its miss rate by spending more.

**ROC prediction target.** The ROC curves in Figure 4(a) score each method as a binary classifier over trials. The label is whether that trial's cascade size $C$ exceeded the median cascade size across all trials; the score is the quantity each method ranks agents or configurations by, namely $\hat{s}$ from (4) for the placement-aware monitor, node degree for the degree-centrality baseline, resistance variance $\hat{\sigma}^2(\hat{r})$ for the variance-only monitor, and the corresponding internal score for the provenance and vertex-cut heuristics. AUC is computed over the same trial set for every method.

**Screening threshold $\tau^*$.** The heterogeneity level above which placement effects are detectable at all. Below $\tau^*$, every agent transmits with nearly the same effective probability, so topology reroutes propagation without gating it and no placement signal can separate conditions. $\tau^*$ is a property of the deployment rather than a universal constant, and is estimated from the heterogeneity sweep underlying Figure 3.

# D The Live-Cell Regime: Conditioning on Memory and Heterogeneity

Figure 3 reproduces the full $2 \times 2$ (memory $\times$ heterogeneity) panel referenced in §4.2. Only the local-memory, high-heterogeneity cell shows a clean risky $>$ random $>$ protective separation; the other three collapse, consistent with the model's prediction that placement effects require both private/local agent memory (so that information must traverse edges rather than being broadcast) and heterogeneity above a screening threshold $\tau^*$ (so that there is enough resistance variation for placement to act on).

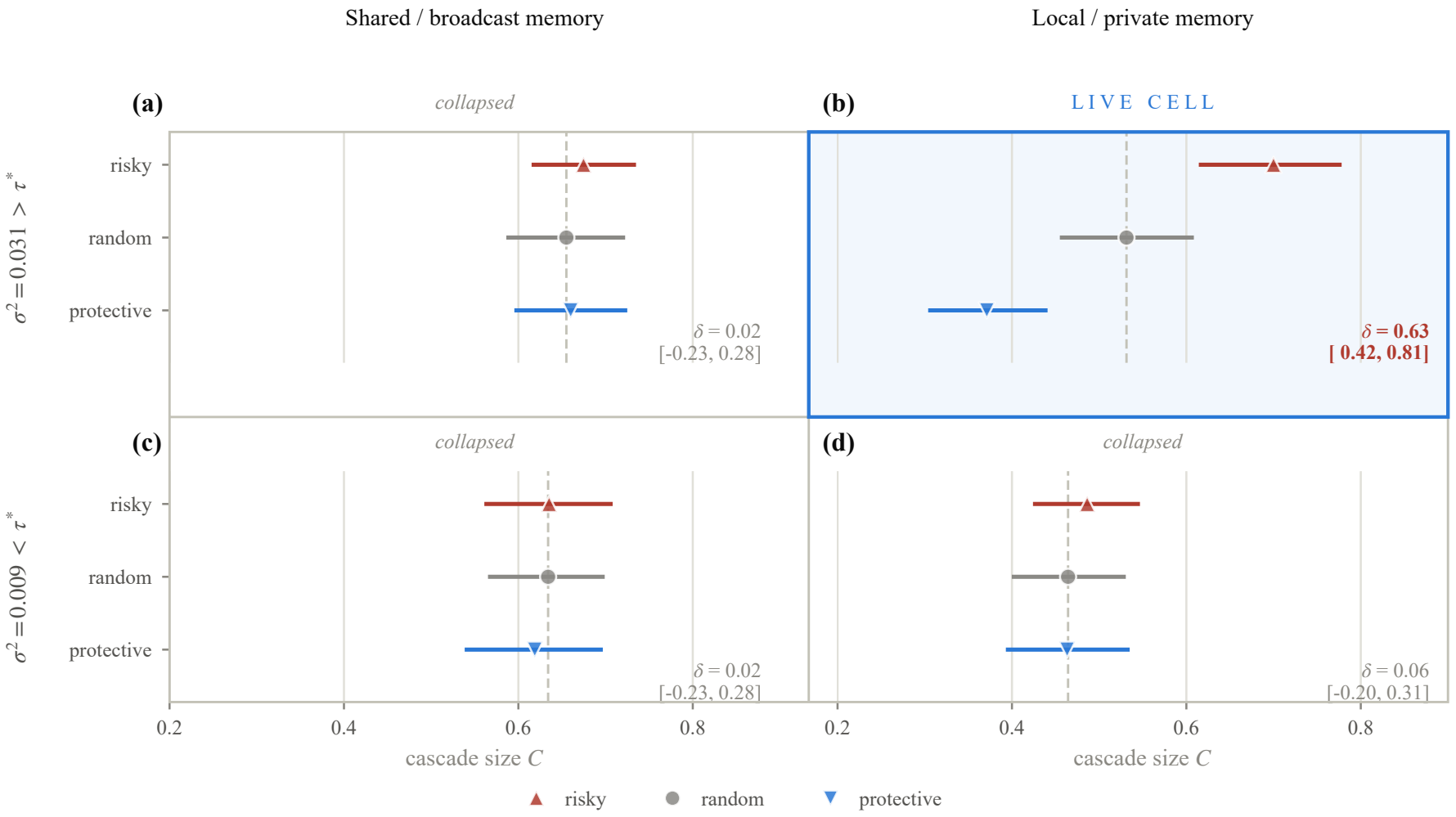

Figure 3: The placement effect is conditional on a live cell, not universal. Each panel shows cascade size $C$ for risky, random, and protective placements under one of four (memory $\times$ heterogeneity) conditions. Only the local-memory, high-heterogeneity cell (top right, boxed) shows a clean risky $>$ random $>$ protective separation ($\delta = 0.63$, 95% CI $[0.42, 0.81]$); the other three collapse ($\delta \leq 0.06$). This is the “live cell” predicted by the theory: placement effects require both private/local agent memory and heterogeneity above a screening threshold $\tau^*$.

# E Monitoring under a fixed evaluation budget

Figure 4 reports the detailed monitoring comparison referenced in §4.3. As a cascade classifier, the placement-aware score dominates every baseline tested, including the internal structural baselines (degree-centrality, provenance-heuristic, minimum-vertex-cut guarding) and the external aggregate-monitoring baseline modeled on ARCF/MAST [Arora and Singh, 2026, Cemri et al., 2025]; the variance-only monitor performs barely above chance (AUC 0.56), mirroring the near-null $R^2$ in Figure 1. Under a fixed LLM-judge call budget, routing calls to placement-aware-flagged agents reduces cascade miss rate faster than uniform routing at every budget level tested.

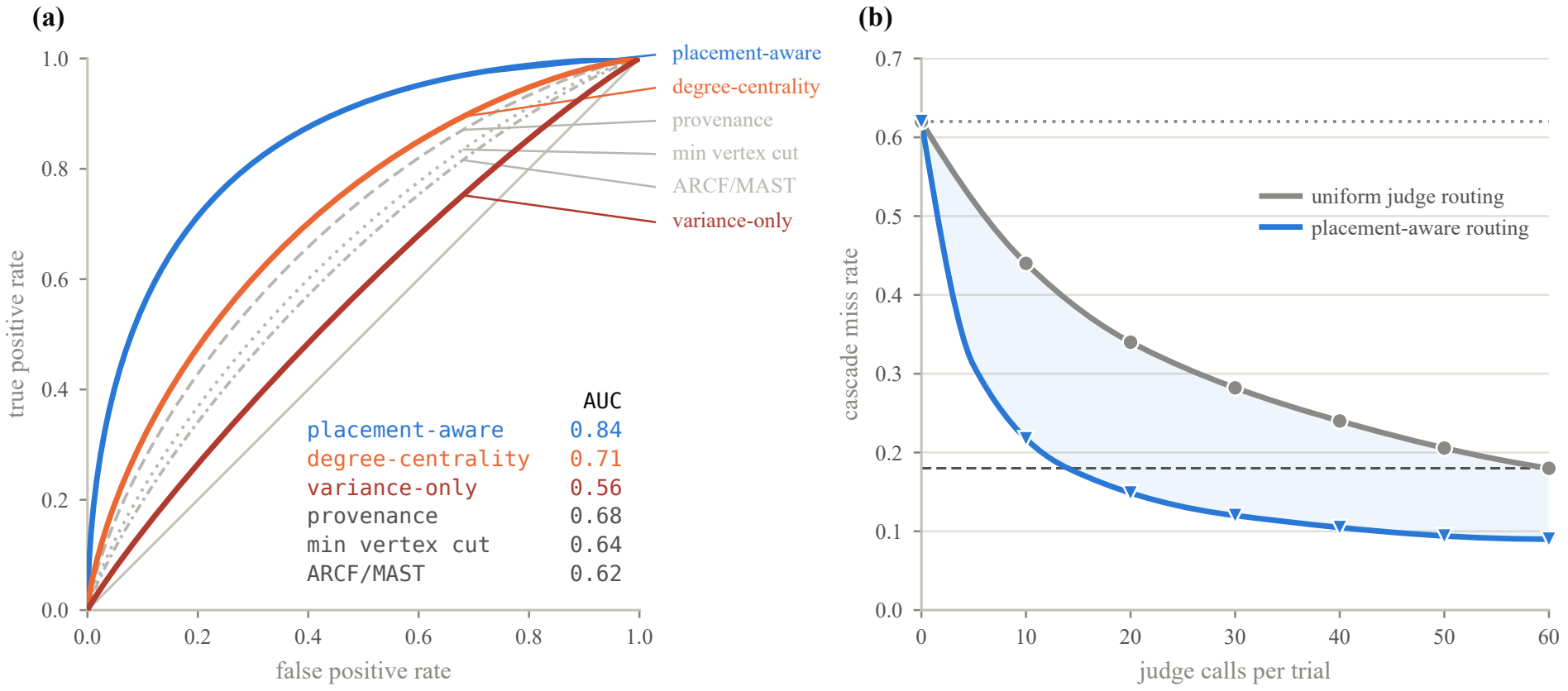

Figure 4: Placement-aware monitoring is more accurate and more efficient than aggregate or structural baselines. (a) ROC curves: placement-aware (AUC 0.84) outperforms degree-centrality (0.71), provenance-heuristic (0.68), minimum-vertex-cut (0.64), an ARCF/MAST-style aggregate monitor (0.62), and a variance-only monitor (0.56, barely above chance). (b) At matched LLM-judge call budget, routing calls to placement-aware-flagged agents reduces cascade miss rate faster than uniform routing at every budget level tested.